# A Diffusion Method for Nonmonotone General-Sum Games with Population Convergence Analysis

Seth Golembeski[1], Anirban Mazumdar[2], and Shreyas Kousik[3]

***Abstract*—Robust control, adversarial games, and complex human behaviors can all be modeled via game theory. State-of-the-art game theory solvers make strong assumptions about the structure of games (e.g., monotone and smooth), limiting their applicability to such complex problems. Model-Based Diffusion is a solver strategy that overcomes these problems, but is limited to scalar optimization. This work presents a zeroth-order sampling-based optimizer inspired by diffusion optimization with population convergence guarantees for nonmonotone games, with practical demonstrations on strongly nonmonotone, nonsmooth games. We demonstrate the new algorithm in a variety of experiments, including a linear quadratic baseline, training Generative Adversarial Networks, and a robust autonomous vehicle racing problem.**

## I. Introduction

Game theory spans a wide range of problems from robust optimal control [4], adversarial robotics [20], machine learning [12], and economics & operations research [9]. In all of these problems, it is beneficial to compute low-exploitability actions from which agents have weak incentive to deviate. The canonical special case with zero exploitability is referred to as the Nash equilibrium [16], where no agent can unilaterally deviate to improve its reward. Finding such a set thus allows agents to pick actions which are stable against unilateral deviation.

Classical analytic game theory and modern computational methods most often focus on problems which are monotone and smooth; but these conditions are violated by many games, particularly in robotics. Monotonicity is the game-theoretic dual of convexity, a common requirement for standard optimization. Sampling-based optimization mitigates the nonconvexity problem – famously, Model-Predictive Path Integral (MPPI) – with recent works in Sampling-Based Optimization (SBO) [17, 25] posing the method as a homotopy of problems that are made progressively convex.

In this work, we extend the above properties to game-theoretic problems and introduce our new algorithm, **G**ame **N**ash-seeking via **O**dd-tilt **M**onotone-region **E**xpansion (GNOME). GNOME operates by constructing a homotopy of subproblems that expand a monotone region about an equilibrium. This work provides the following contributions:

- A novel, nonmonotone game-theoretic solver (GNOME)
- Experiments spanning AI/ML, robust model-predictive control, and a classical benchmark
- Proofs of convergence and expansion of monotonicity

[1] Seth Golembeski is with the Daniel Guggenheim School of Aerospace Engineering, Georgia Institute of Technology, Atlanta, GA 30332 USA (e-mail: sgolembeski3@gatech.edu).

[2] Anirban Mazumdar is with the George W. Woodruff School of Mechanical Engineering, Atlanta, GA, 30332 USA and Sandia National Laboratories, Albuquerque, NM, 87123 USA (e-mail: anirban.mazumdar@me.gatech.edu).

[3] Shreyas Kousik is with the George W. Woodruff School of Mechanical Engineering, Atlanta, GA, 30332 USA (e-mail: shreyas.kousik@me.gatech.edu).

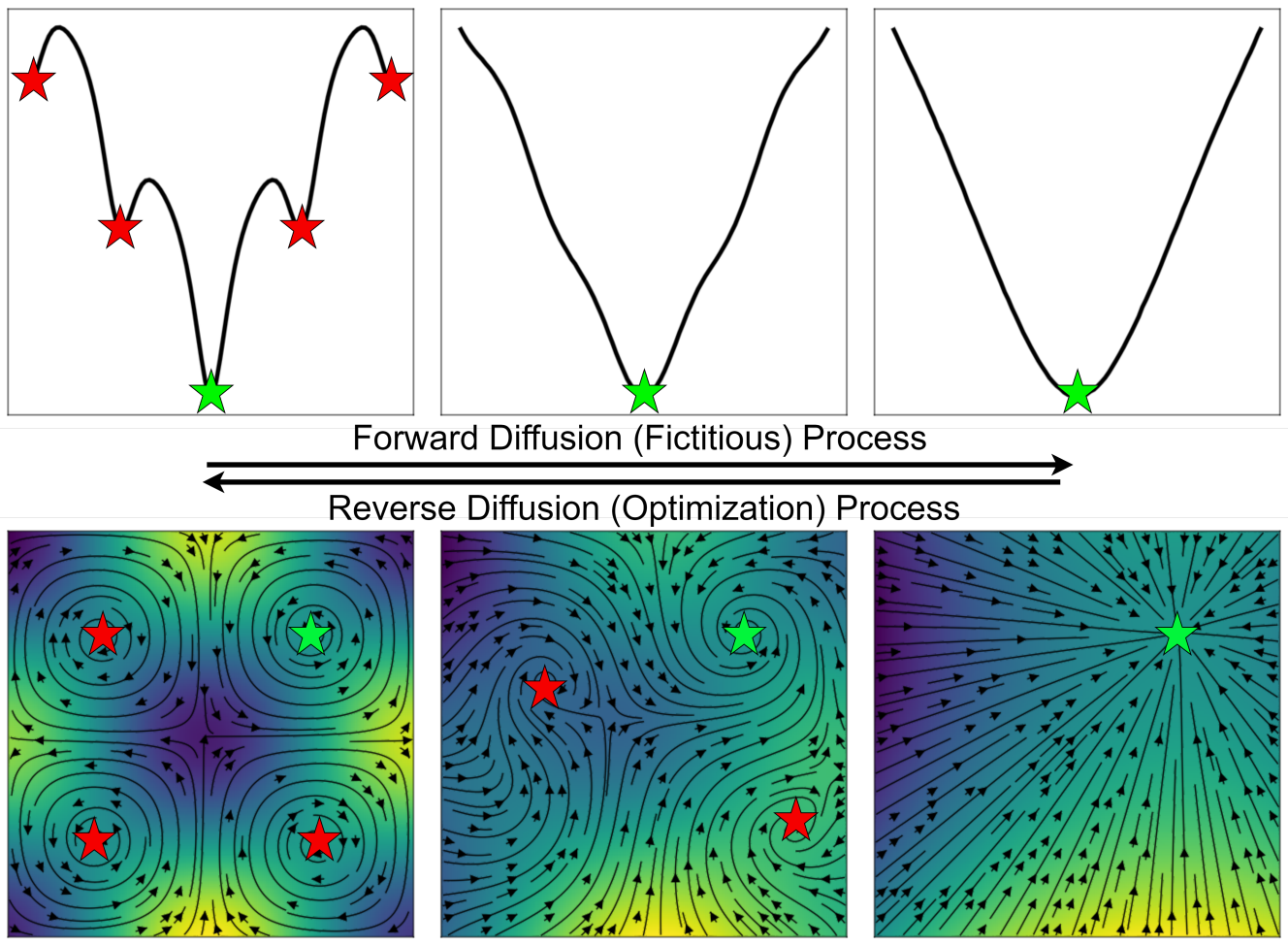

Fig. 1: SBO (top) converts a nonconvex scalar objective into increasingly convex ones. Our proposed GNOME solver (bottom) does the same for games: increasing noise increases the monotone radius. Solutions are shown in green, spurious stationary points in red.

The remainder of the paper is organized as follows: Sec. II describes related work, Sec. III describes relevant useful mathematical concepts, Sec. IV describes our algorithm and our derivation, Sec. V proves convergence, and Sec. VI describes our three experimental environments and their results.

## II. Related Work

The present work lies at the intersection of SBO and game solvers.

### *A. Sampling-Based Optimization*

SBO refers to a family of zeroth-order optimizers that draw samples from some distribution to query and optimize an objective. In the control setting, one of the most famous is MPPI [21] used for Model-Predictive Control (MPC), while the machine learning field uses Stochastic Gradient Descent (SGD) extensively [8, 27, 7, 2].

Recent work argues that the process of sampling improves the convexity of the problem at runtime, making it easier to globally solve nonconvex problems [18, 25, 17]. This is a homotopy approach. Homotopy approaches are a class of methods that transform difficult problems into simpler ones with a continuous mapping across some parameter; in this case, the sampling noise. This is conventionally written as $H(x, t)$, where $H(\cdot, 1)$ yields the original function $F$. At $H(\cdot, 0)$, the homotopy gives a different vector field that is designed to have a simpler solution. As $t$ is varied on $[0, 1]$, the problem is gradually made more accurate, and the subproblem approaches the true solution [1]. Homotopy methods are also known as continuation methods.

### *B. Existing game solvers*

Existing game solvers struggle with nonmonotone games. Monotonicity can be thought of as the game-theoretic generalization of convexity on the vector field; in the scalar case, convexity produces a monotone gradient. For any vector field $F$, $a$-strong monotonicity is defined as

$$\langle F(v) - F(w), v - w \rangle \geq a \|v - w\|^2, a \geq 0. \tag{1}$$

Classical methods including interior point, Gradient Descent-Ascent (GDA), and proximal point methods require monotonicity to guarantee convergence [10] as do conventional implementations of the homotopy concept [1, 23]. A nonmonotone field on which they fail is shown in Figure 1. If started in the wrong basin, they will converge to a local saddle point rather than true Nash.

Best-Response MPPI [22] is, to the authors' knowledge, the closest SBO game-theoretic solver to GNOME. However, BR-MPPI is only guaranteed to converge for cooperative (potential) games. Stein Variational game methods [26] are related in that they also use diffusion methods to solve games; however, they deal with coordination and consensus in picking an equilibrium while ours finds the equilibrium itself. Several other sampling-based methods exist using Gaussian smoothing [24, 11], but are generally limited to 2-player games, conditions like Polyak-Łojasiewicz or Minty, contrasted with our expanding monotonicity mechanism. They also do not consider the exponential tilting term present in this work.

## III. Preliminaries

### *A. Notation and Game Theory Overview*

Iterations proceed forward, indexed on $i$. Parenthetical superscripts are used to represent time indices. $\langle \cdot, \cdot \rangle$ represents the inner product. $D$ is the total derivative. The operator $[h]$ indicates the projection of a tensor onto a vector $h$.

Game theory is typically concerned with the setting of an $M$-agent game where each agent $m$ has an associated strategy $x_m$ composing the joint strategy $x \in \mathbb{R}^d$. Each agent has an associated loss function $\ell_m(x) : \mathbb{R}^d \to \mathbb{R}$ which represents how much that agent loses from a given joint strategy. Players seek to minimize their own cost. A given player's action is typically written as $x_m$, and the actions of all players except $m$ can be written as $x_{-m}$.

A point $z^\star$ is a Nash equilibrium iff $z_m = \arg\min_z \ell_m(z_m, z^\star_{-m}) \, \forall \, m$ - ie, no agent can deviate to improve its own cost. Nash equilibria can be proven to exist in a number of cases, but are not always present or provably present [16].

### *B. Definitions*

We now define the game environments we focus on.

**Definition 1** (Game setting)**.** *A game has $m \in [1..M]$ players each with action $x_m \in \mathcal{X}_m = \mathbb{R}^{d_m}$. The joint action is $x = (x_1, \cdots, x_M) \in \mathcal{X} = \prod_{m \in M} \mathcal{X}_m$. Each player has a loss $\ell_m(x)$ which they seek to minimize. The joint dimension $d = \sum d_m$.*

Then, define the diffusion process and the induced smoothed objective. This objective is progressively convexified by noise, which allows the global convergence results for scalar optimization in [25]. We re-derive similar properties for games later.

**Definition 2** (Diffusion process)**.** *We deal with a specific form of diffusion. Minimally, there is an iterate $x^{(i)}$ that is subject to noise $t^{(i)}$ at every $i \in [1..N]$. We define a positive and negative process to be motivated later; they are indexed with sign $s \in \{-1, 1\}$ with magnitude $\tau \in \mathbb{R}^+$, typically 1.*

For convenience going forward, we use $s$ as shorthand to refer to the positive and negative diffusion processes.

**Definition 3** (Smoothed objective)**.** *Define the diffusion proposal $\varphi_t \coloneqq \mathcal{N}(0, tI), \sigma^2 \equiv t$. The playerwise smoothed objective is then (see also: [25])*

$$g^{(i)}_{mts}(x) \coloneqq -\frac{s}{\tau} \log \underbrace{\mathbb{E}\left[\exp\left(\frac{-s\tau}{\lambda^{(i)}} \ell_m(x + \xi)\right)\right]}_{\text{Partition function } Z^{(i)}_{mts}}, \ \xi \sim \varphi_t. \tag{2}$$

*The partition function can equivalently be written as*

$$Z^{(i)}_{mts}(x) \coloneqq \int \exp\left(\frac{-s\tau}{\lambda} \ell_m(y)\right) \varphi(x - y) dy. \tag{3}$$

*Define the diffusion posterior. In this case, $x$ is the mean, while $y$ is the point at which we desire to evaluate likelihood.*

$$q^{(i)}_{mts}(x, y) \coloneqq \frac{1}{Z^{(i)}_{mts}(x)} \exp\left(\frac{-s\tau}{\lambda} \ell_m(y)\right) \varphi(x - y) \tag{4}$$

*At each homotopy stage, $\lambda$ is treated as fixed when taking derivatives.*

We now define several standard operators.

$$\text{rows}(A_1, \cdots, A_M) = \text{col}(P_1 A_1, \cdots, P_M A_M), A \in \mathbb{R}^{d,d} \tag{5}$$

$$\text{sym}(C) \coloneqq (C + C^T)/2 \tag{6}$$

$$[c]_+ \equiv \max(c, 0) \tag{7}$$

The operator $\mathbb{B}(C, r)$ constructs radius $r$ ball centered at $C$.

## IV. Proposed Algorithm

In this section, we introduce our proposed algorithm. First, we show why the natural approach of using standard diffusion estimators introduces instability, motivating the construction of an *odd operator*. Then, we use the odd operator to enable our algorithm. We prove convergence later in Section V.

## *A. Motivating Failure of the Naïve Operator*

We first introduce the pseudogradient. The game equivalent of gradient descent optimization is Gradient Descent-Ascent (GDA), which takes simultaneous gradient steps on all players' objectives which are concatenated into the pseudogradient. In general, this is written as

$$F(x) := \begin{bmatrix} \nabla_{x_1} \ell_1(x) \\ \vdots \\ \nabla_{x_M} \ell_M(x) \end{bmatrix}, \; x^{(i+1)} \leftarrow x^{(i)} - \eta^{(i)} F(x) \tag{8}$$

Since SBO convexifies objectives and then uses standard gradient descent on the convexified surface, a natural first approach would be to replace the analytic gradient estimate with that of the diffusion process; however, this induced field is provably anti-monotone for simple games.

**Proposition IV.1** ( Naïve Signed Smoothing Introduces Anti-monotonicity)**.** *Consider the 2-player bilinear game:*

$M = 2, \quad \mathcal{X}_m \in \mathbb{R}, \quad \ell_1 = \frac{1}{2} x^T H x, \quad \ell_2 = -\frac{1}{2} x^T H x, \quad H := \begin{bmatrix} 0 & 1 \\ 1 & 0 \end{bmatrix}$

*The naive estimator*

$$F_{\text{ex}}(x) := \begin{bmatrix} \nabla_{x_1} g_{1t+}(x) \\ \nabla_{x_2} g_{2t+}(x) \end{bmatrix} \tag{9}$$

*is strongly nonmonotone.*

*Proof.* For the first agent, write the unnormalized posterior

$$Q_1(dw|x) \propto \exp\left( \frac{-1}{2t} \|w - x\|^2 - \frac{\tau}{2\lambda} w^T H w \right) dw \tag{10}$$

$$\propto \exp\left( \frac{-1}{2t} \left( w^T (I + cH) w - 2x^T w \right) \right), \tag{11}$$

where $0 < c := \frac{\tau t}{\lambda} < 1$. The means of these distributions are then

$$\mu_{1ts} = \frac{x_1 - c x_2}{1 - c^2} \tag{12}$$

$$\mu_{2ts} = \frac{c x_1 + x_2}{1 - c^2}. \tag{13}$$

Then, the gradients of the smoothed objectives are

$$\nabla_{x_1} g_{1t+} = \frac{1}{\lambda} \frac{1}{c} (x_1 - \mu_{1ts}) = \frac{1}{\lambda} \frac{x_2 - x_1 c}{1 - c^2} \tag{14}$$

$$\nabla_{x_2} g_{2t+} = -\frac{1}{\lambda} \frac{x_1 + x_2 c}{1 - c^2}, \tag{15}$$

making the total gradient estimator:

$$F_{\text{ex}}(x) = \frac{1}{\lambda} \frac{1}{1 - c^2} \begin{bmatrix} -c & 1 \\ -1 & -c \end{bmatrix} x \tag{16}$$

$$= \underbrace{\frac{1}{\lambda} \frac{1}{1 - c^2} \begin{bmatrix} 0 & 1 \\ -1 & 0 \end{bmatrix}}_{\text{Rotational}} x \underbrace{- \frac{1}{\lambda} \frac{c}{1 - c^2}}_{\text{Nonmonotone}} x \tag{17}$$

□

Careful reworking of the above for both $s$ reveals that the nonmonotone term is present for both signed estimators. We note that, while we did not prove that this is true for all games, we found empirically that this divergent estimator did not work in any of the games tested.

## *B. The Odd Operator*

To remove this effect, we take the difference of both signed processes to subtract off this component, constructing what we call the odd operator $F_{\text{odd},t}$ and canceling the nonmonotone term. This operator retains rotational properties of a game and expands the monotone region, as we will show later. This is the game-theoretic dual of the SBO expanding-convex-basin argument. As $\tau \downarrow 0$ the odd operator reduces to the normalized Gaussian-smoothed pseudogradient, which admits a standard Stein estimator. We show the effect of the odd subtraction in Fig. 2, illustrating the non-monotone operator's divergence and the convergence of the GNOME algorithm for the bilinear game.

**Definition 4** (Odd vector operator)**.** *Define the odd-smoothed loss* $\tilde{\ell}_{mt}(x) := \frac{1}{2}(g_{mt+}(x) + g_{mt-}(x))$*. Note that the sign becomes an addition due to the inclusion of* $s$ *in the definition of* $g$*. Then,*

$$F_{\text{odd},t}(x) := \text{col}(P_1 \nabla \tilde{\ell}_{1t}(x), \cdots, P_M \nabla \tilde{\ell}_{Mt}(x)) \tag{18}$$

*wherein* $P_m \in \mathbb{R}^{d_m, d}$ *is a selector matrix for the actions of* $m$ *and* $\text{col}$ *is a vertical stacking.*

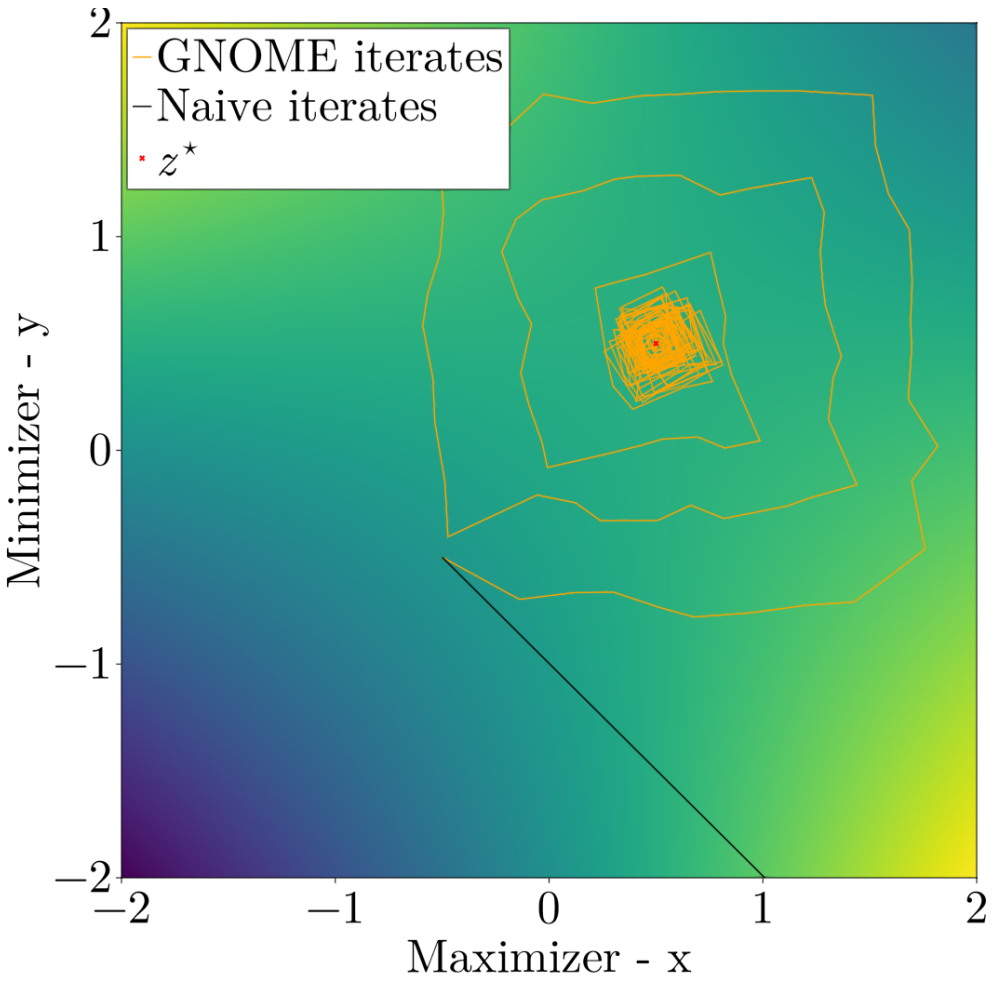

Fig. 2: An illustrative failure mode on the bilinear game $\ell_1 = -\ell_2 = (x - 0.5)(y - 0.5)$, where the basic estimator induces nonmonotonicity.

In addition to the behavior of the opposing signs canceling destabilizing terms, the positive sign can also be thought of as a risk-sensitive term. Prior work [6] demonstrates that the sign-change can change whether the gradient is “optimistic” or “pessimistic”, i.e., whether it seeks high losses or avoids low losses. The odd operator balances these two terms.

## *C. The GNOME Algorithm*

Having defined the odd operator, we now present our complete algorithm in Algorithm 1. The algorithm uses the odd operator to perform what is, essentially, a standard gradient descent-ascent on the smoothed vector field. Algorithms 2 to 4 contain definitions for various calculation of temperature, in addition to the basic choice of a constant $\lambda$.

The inner homotopy solver can use any standard Variational Inequality (VI) solver; we consider GDA, OGDA, and EGDA. GDA is a standard gradient descent, OGDA uses the last gradient to stabilize, and EGDA performs a lookahead with new samples to stabilize the rotation. They are shown in Table I.

TABLE I: Variational inequality methods.

| Method | Update rule |
|---|---|
| GDA | $x^{(i+1)} \leftarrow x^{(i)} - \eta^{(i)} F^{(i)}_{\text{odd},t}(x^{(i)})$ |
| OGDA | $x^{(i+1)} \leftarrow x^{(i)} - 2\eta^{(i)} F_{\text{odd},t}(x^{(i)})$ <br> $+\, \eta^{(i)} F_{\text{odd},t}(x^{(i-1)}), \quad i > 2$ <br> *GDA otherwise* |
| EGDA | $\tilde{x}^{(i+1)} \leftarrow x^{(i)} - \eta^{(i)} F_{\text{odd},t}(x^{(i)}),$ <br> $x^{(i+1)} \leftarrow x^{(i)} - \eta^{(i)} F_{\text{odd},t}(\tilde{x}^{(i+1)})$ |

**Algorithm 1** GNOME

**Input:** $x^{(1)}$<br>
**for** $i = 1$ to $N$ **do**<br>
 $\mathcal{Y}_{k,:} \overset{\text{i.i.d.}}{\sim} \mathcal{N}(x^{(i)}, t^{(i)}), \quad k = 1, \ldots, n_{\text{s}}$<br>
 $\lambda \leftarrow$ Calculate lambda subprogram $\triangleright$ Constant lambda, DIDA-annealing [25], or ESS Floor<br>
 $\text{scores} \leftarrow \tau \begin{bmatrix} \ell_1(\mathcal{Y}_{1,:}) & \cdots & \ell_M(\mathcal{Y}_{1,:}) \\ \vdots & \ddots & \vdots \\ \ell_1(\mathcal{Y}_{n_{\text{s}},:}) & \cdots & \ell_M(\mathcal{Y}_{n_{\text{s}},:}) \end{bmatrix} / \lambda$<br>
 $w_+ \leftarrow \text{softmax}_m(-\text{scores})$ $\triangleright$ $\text{Softmax}_m$ softmaxes over column $m$<br>
 $w_- \leftarrow \text{softmax}_m(\text{scores})$ $\triangleright$ $\mathbb{R}^{n_{\text{s}},M}$<br>
 $w_{\text{odd}} \leftarrow \frac{1}{2\tau t}(w_- - w_+)$<br>
 $F_{\text{odd},t} \leftarrow \sum_{m \in M} P_m^T P_m (\mathcal{Y}^T w_{\text{odd}})_{:,m}$ $\triangleright$ Each agent selects only own elements of own row<br>
 $x^{(i+1)} \leftarrow$ Homotopy inner subprogram $\triangleright$ GDA, EGDA, or OGDA<br>
**end for**

Algorithms 2 and 3 uses a simple bisection to enforce a desired Effective Sample Size (ESS). ESS describes the effective number of samples that could replicate the given distribution, and is often used as a proxy for estimator quality. By enforcing a floor, we can impose a minimum “quality” estimate. We find empirically that this often performs best, taking the benefits of a fixed $\lambda$ but mitigating low-temperature numeric blowups.

**Algorithm 2** Bisect Lambda to Enforce an ESS Floor

**function** BISECTLAMBDA($r, \text{ESS}_{\min}, \lambda_{\text{base}}$)<br>
 $w(\lambda) \leftarrow \text{softmax}(r/\lambda)$<br>
 $\text{ESS}(w) \leftarrow \left(\sum_k w_k\right)^2 / \sum_k w_k^2$<br>
 $f(\lambda) \leftarrow \text{ESS}_{\min} - \text{ESS}(w(\lambda))$<br>
 Find $\lambda^\star$ satisfying $f(\lambda^\star) = 0$ by bisection on $[\lambda_{\text{base}}, 10^9]$<br>
 **if** a root is found **then**<br>
  **return** $\lambda^\star$<br>
 **else**<br>
  **return** $\lambda_{\text{base}}$<br>
 **end if**<br>
**end function**

**Algorithm 3** ESS Floor Lambda Calculation

**Input:** rewards $\text{rews} \in \mathbb{R}^{n_{\text{s}} \times M}$, minimum ESS $\text{ESS}_{\min}$, base temperature $\lambda_{\text{base}}$<br>
**for** $m = 1$ to $M$ **do**<br>
 $\lambda_m^+ \leftarrow \text{BisectLambda}(\text{rews}_{:,m}, \text{ESS}_{\min}, \lambda_{\text{base}})$<br>
 $\lambda_m^- \leftarrow \text{BisectLambda}(-\text{rews}_{:,m}, \text{ESS}_{\min}, \lambda_{\text{base}})$<br>
 $\lambda_m \leftarrow \max(\lambda_m^+, \lambda_m^-)$ $\triangleright$ One shared $\lambda$ for both signs<br>
**end for**<br>
**return** $\lambda = [\lambda_1, \ldots, \lambda_M]$

Algorithm 4 uses an annealing approach to calculate $\lambda$. This was first proposed in Yi [25] and is intended to improve convergence, however, we find empirically that it can add variability. Additionally, as $\text{std}(\text{rews}) \to 0$, this can cause a division by 0.

**Algorithm 4** DIDA Lambda Calculation

**function** DIDALAMBDA(rews)<br>
 **for** $m = 1$ to $M$ **do**<br>
  $\lambda_m \leftarrow \text{std}(\text{rews}_{:,m})$<br>
 **end for**<br>
 **return** $\lambda = [\lambda_1, \ldots, \lambda_M]$<br>
**end function**

While we benchmark all of the above algorithms, we recommend use of the ESS bisection or constant $\lambda$, as they generally provide lower variability and easier troubleshooting.

## V. CONVERGENCE ANALYSIS

This section describes the analytic performance of the algorithm. In the first subsection we provide shared definitions and assumptions. Then, we prove that the sampler improves the monotonicity radius. Finally, we show that the iterates remain in the monotone region. This is a similar homotopy construction to that of [25], but with monotonicity instead of convexity.

### *A. Assumptions*

To enable proving monotonicity expansion and convergence, we first define several enabling assumptions

**Assumption 1** (Original game's Nash)**.** *The original game has a (not necessarily unique) Nash equilibrium* $z^\star$.

This assumption ensures that an equilibrium exists. Since it allows multiple equilibria, this admits any game that has equilibria, and is necessary to establish convergence to an equilibrium.

**Assumption 2** (Original game regularity)**.** *Each* $\ell_m$ *is* $C^2$*, the first two derivatives have polynomial growth, and there exist scalars* $A, B \geq 0$ *such that*

$$|\ell_m(z^\star + u) - \ell_m(z^\star)| \leq A + B\|u\|^2 \tag{19}$$

*i.e., the loss function has quadratically bounded growth. Note that, for the restricted case of bounded* $\ell$*,* $B \equiv 0$.

*Fix also* $K > 0$ *and* $p \in \mathbb{Z} \geq 0$ *such that*

$$\|\nabla^j \ell_m(z^\star + u)\| \leq K(1 + \|u\|^p) \ \forall \ j \in \{1, 2\}. \tag{20}$$

Twice differentiability and polynomially bounded derivatives are necessary to permit differentiation under the integral. The quadratic growth condition ensures normalizability. These assumptions accommodate common smooth quadratic or bounded losses.

**Assumption 3** (Original game curvature)**.** *Denote the original game's derivatives with*

$$g_m \coloneqq \nabla \ell_m \tag{21}$$

$$H_m \coloneqq \nabla^2 \ell_m \tag{22}$$

$$F \coloneqq \operatorname{col} P_m g_m \tag{23}$$

$$DF \coloneqq \operatorname{col} P_m H_m \tag{24}$$

*Then, assume that there exists $\mu > 0$ such that the original game is $\mu$-monotone on some ball $\mathbb{B}(z^\star, r_\star)$ about the equilibrium and its curvature loss elsewhere is finite and integrable.*

$$\operatorname{sym} DF(y) \succeq \mu I_d \ \forall \ y \ \in \mathbb{B}(z^\star, r_\star) \tag{25}$$

$$w_\mu(y) \coloneqq [\mu - \lambda_{\min}(\operatorname{sym} DF(y))]_+ \tag{26}$$

$$W_\mu \coloneqq \int_{\mathbb{R}^d} w_\mu(y) dy < \infty \tag{27}$$

This assumption is required to bound the bad curvature induced in the game. If the bad curvature dominates, the algorithm is expected to be divergent. This accommodates games that have a region(s) of monotonicity mixed with nonmonotonicity, i.e., the game-theoretic dual of a problem with a locally convex regions.

## *B. Expanding monotonicity*

Under the above assumptions, we prove an expanding monotonicity radius. In particular, we make two claims: first, the normalized odd operator is well-defined and Lipschitz on a ball centered at the Nash equilibrium $z^\star$; and second, the smoothed pseudogradient is consequently monotone on that ball. These are valid for games with the above assumptions and fixed $\beta \coloneqq \frac{\tau}{\lambda}$.

**Theorem V.1** (Expanding Monotonicity)**.** *Start with Assumptions 1 to 3. Fix a maximum noise level $T > 0$, radius parameter $\alpha > 0$, and radius $S \geq \alpha\sqrt{T}$. Let*

$$\Delta_\alpha \coloneqq \frac{C_{d,\alpha} W_\mu}{r_\star^d}, \text{ where} \tag{28}$$

$$C_{d,c} \coloneqq \frac{1}{(2\pi)^{d/2}} \sup_{v>0} v^d \exp\left(-\frac{[v-c]_+^2}{2}\right). \tag{29}$$

*Pick a $\rho \in (0, 1)$ such that*

$$\Delta_\alpha < \rho\mu. \tag{30}$$

*and define the normalized odd operator*

$$G_{\beta,t}(x) = \lambda F_{\text{odd},t}. \tag{31}$$

*Then, for all $0 < t \leq T$ and $x \in \mathcal{R}_t \coloneqq \mathbb{B}(z^\star, \alpha\sqrt{t})$, there exists a $\beta >\in \mathbb{R}_{>0}$ for which $G_{\beta,t}$ is well-defined and there exist $L_{\text{odd}}, m_\beta > 0$ such that $G_{\beta,t}$ is $L_{\text{odd}}$-Lipschitz and at least $m_\beta$ strongly monotone.*

*Proof.* The proof of this theorem proceeds in several steps: first, we bound the behavior of the distribution of the loss landscape around the equilibrium point. Second, we decompose the gradient estimator into two separate parts (one due to game curvature and one due to exponential tilting). Finally, we combine the first bounds with the second decomposition to impose constraints on the induced curvature.

**1. Bounding Underlying Distribution.** First, take $Y = x + \sqrt{t}\epsilon,\ \epsilon \sim \mathcal{N}(0, I_d)$, $\|x - z^\star\| \leq S$, and $0 < t \leq T$. We seek to bound the distribution of the loss around the equilibrium, $|\delta_m(Y)|$. Without loss of generality, we shift the loss to the value at the equilibrium:

$$\delta_m(y) \coloneqq \ell_m(y) - \ell_m(z^\star). \tag{32}$$

Recalling the game regularity bounds $A$ and $B$ from Asm. 2, define

$$U \coloneqq A + 2BS^2 \text{ and} \tag{33}$$

$$V \coloneqq 2BT. \tag{34}$$

Then, using Asm. 2, we have

$$|\delta_m(Y)| = |\ell_m(Y) - \ell_m(z^\star)| \tag{35}$$

$$\leq A + B\|Y - z^\star\|^2 \tag{36}$$

$$= A + B\|x - z^\star + \sqrt{t}\epsilon\|^2 \tag{37}$$

$$\leq A + 2BS^2 + 2BT\|\epsilon\|^2 \tag{38}$$

$$= U + V\|\epsilon\|^2, \tag{39}$$

Now define

$$E_0 \coloneqq U + V\|\epsilon\|^2. \tag{40}$$

Then

$$|\delta_m(Y)| \leq E_0(\epsilon). \tag{41}$$

Define a zero-mean Gaussian with covariance $t$.

$$\varphi_t(u) \coloneqq (2\pi t)^{-d/2} \exp(-\|u\|^2/(2t)). \tag{42}$$

Define also an upper bound on $\beta$ and $\theta$. This value comes from Eq. (73) later, but is stated here to guarantee normalizability of the Gaussians. Define $\theta \in \mathbb{R}$ such that

$$\theta \leq \beta \coloneqq \frac{\tau}{\lambda} \leq b_0 \coloneqq \frac{1}{(4(U + (d+1)V))}. \tag{43}$$

Then, using Jensen's inequality, we bound the following distribution:

$$\frac{\exp(\theta\delta_m(Y))}{\mathbb{E}_\varphi[\exp(\theta\delta_m(Y))]} \leq \exp(\beta E_0(\epsilon) + \beta\mathbb{E}_\varphi[E_0(\epsilon)]). \tag{44}$$

Next, we write the odd operator in terms of the above $\delta$, starting with the *tilted distribution* $Q$:

$$Q_{m,\theta}^{x,t}(dy) := \frac{\exp(\theta\delta_m(y))\varphi_t(y-x)\,dy}{\int_{\mathbb{R}^d} \exp(\theta\delta_m(v))\varphi_t(v-x)\,dv},$$

$$G_{\beta,t}(x) := \operatorname{col}_m \frac{P_m\big(\mathbb{E}_{Q_{m,\beta}^{x,t}} Y - \mathbb{E}_{Q_{m,-\beta}^{x,t}} Y\big)}{2\beta t} \equiv \lambda F_{\text{odd},t}. \tag{45}$$

**2. Gradient Estimator Decomposition.** Define the gradient estimator, which we will later write the odd operator in terms of.

$$\begin{aligned} \mathcal{A}_{m\theta} &:= \log \int \exp(\theta\delta_m(y))\varphi_t(y-x)dy \\ &= \log \mathbb{E}_{\varphi}[\exp(\theta\delta_m(Y))]. \end{aligned} \tag{46}$$

Recall the covariance identity for a vector $g$.

$$\operatorname{cov}_Q(g,g) = \mathbb{E}_Q\left[(g-\mathbb{E}_Q[g])(g-\mathbb{E}_Q[g])^T\right], \tag{47}$$

Note, the derivatives of $\mathcal{A}$ are

$$\nabla \mathcal{A}_{m\theta} = \frac{\mathbb{E}_{Q_{m,\theta}}[Y]-x}{t} = \theta\mathbb{E}_{Q_{m,\theta}}[g_m] \tag{48}$$

$$\nabla^2 \mathcal{A}_{m\theta} = \theta\mathbb{E}_{Q_{m,\theta}}[H_m] + \theta^2 \operatorname{cov}_{Q_{m,\theta}}(g_m,g_m). \tag{49}$$

Now we can rewrite the normalized odd operator $G$ in terms of the gradient estimator $\mathcal{A}$. For shorthand, write the tilted distribution $Q_{(\cdot)} \equiv Q_{m,(\cdot)}^{x,t}$. Then,

$$G_{\beta t m} = \frac{P_m}{2\beta t}(\mathbb{E}_{Q_\beta}[Y] - \mathbb{E}_{Q_{-\beta}}[Y]) \tag{50}$$

$$= \frac{P_m}{2\beta}(\nabla \mathcal{A}_{m,\beta} - \nabla \mathcal{A}_{m,-\beta}) \tag{51}$$

$$= \frac{P_m}{2}(\mathbb{E}_{Q_\beta}[g_m] + \mathbb{E}_{Q_{-\beta}}[g_m]) \tag{52}$$

Define the odd distribution

$$\widehat{Q}_m := \frac{1}{2}(Q_{m,\beta} + Q_{m,-\beta}). \tag{53}$$

Then the curvature of the normalized odd operator is

$$\begin{aligned} DG_{\beta,t,m} = P_m\mathbb{E}_{\widehat{Q}_m}[H_m] + \frac{P_m\beta}{2}\Big( &\operatorname{cov}_{Q_\beta}(g_m,g_m) + \\ &- \operatorname{cov}_{Q_{-\beta}}(g_m,g_m)\Big). \end{aligned} \tag{54}$$

Define the stacked forms of the above terms with

$$\overline{Q} := \frac{1}{M}\sum_{m=1}^{M} \widehat{Q}_m \tag{55}$$

$$R := \operatorname{col}_m P_m(\mathbb{E}_{\widehat{Q}_m}[H_m] - \mathbb{E}_{\overline{Q}}[H_m]) \tag{56}$$

$$\mathcal{C} := \operatorname{col}_m\left(P_m\frac{\beta}{2}(\operatorname{cov}_{Q_\beta}(g_m,g_m) - \operatorname{cov}_{Q_{-\beta}}(g_m,g_m))\right) \tag{57}$$

Then, recalling assumption Asm. 3,

$$\operatorname{sym} DG_{\beta,t} \succeq (\mu - \mathbb{E}_{\overline{Q}}[w_\mu] - \|R\| - \|\mathcal{C}\|)I, \tag{58}$$

where $I$ denotes the identity matrix.

Next, interpolate between two agents' distributions, and use score function differentiation to bound $R$ and $\mathcal{C}$. Recall the matrix-scalar covariance identity for matrix $H$ and scalar $h$:

$$\operatorname{cov}_Q(H,h) = \mathbb{E}_Q\left[(H-\mathbb{E}_Q[H])(h-\mathbb{E}_Q[h])^T\right] \tag{59}$$

$$= \mathbb{E}_Q\left[H(h-\mathbb{E}_Q h)\right]. \tag{60}$$

$$\delta_u^{mj} = (1-u)\delta_m + u\delta_j \tag{61}$$

$$Q_{u,\theta}^{m,j} \propto \exp(\theta\delta_u^{m,j})\varphi_t \tag{62}$$

$$\frac{d}{du}\mathbb{E}_{Q_{u,\theta}^{m,j}}(H_m) = \theta \operatorname{cov}_{Q_{u,\theta}^{m,j}}(H_m, \delta_j - \delta_m) \tag{63}$$

Define the quantities

$$A_J := \mathbb{E}[\omega J^2] \tag{64}$$

$$A_E := \mathbb{E}[\omega E_0^2] \tag{65}$$

$$C_J := \sqrt{M}\left(2\sqrt{A_J A_E} + A_J\right). \tag{66}$$

Then use Cauchy-Schwarz for the following:

$$J(\epsilon) := K\left[1 + (S + \sqrt{T}\|\epsilon\|)^p\right] \tag{67}$$

$$\omega(\epsilon) := \exp\left(b_0(2U + dV) + b_0 V\|\epsilon\|^2\right) \tag{68}$$

$$\|\mathcal{C}\| \leq \beta\sqrt{M}A_J, \tag{69}$$

$$\|R\| \leq 2\beta\sqrt{M}\sqrt{A_J A_E}, \tag{70}$$

$$\|R\| + \|\mathcal{C}\| \leq C_J\beta. \tag{71}$$

Next, we bound $\mathbb{E}_{\overline{Q}}[w_\mu]$. This allows us to bound the contribution due to adverse rotation. Start with Eq. (44). Let

$$a_\beta := (1 - 2\beta V) \tag{72}$$

$$\Lambda_\beta := \frac{\exp(\beta(2U + dV))}{a_\beta^{d/2}} \tag{73}$$

$$q_{x,\theta}^{m,t}(y) := \frac{\exp(\theta\delta_m(y))}{\mathbb{E}_\varphi[\exp(\theta\delta_m(Y))]}\varphi_t(y-x) \leq \Lambda_\beta\varphi_{t/a_\beta}(y-x). \tag{74}$$

Recalling Eq. (27),

$$\mathbb{E}_{\overline{Q}}[w_\mu] = \int \bar{q}(y)w_\mu(y)dy \tag{75}$$

$$\leq \Lambda_\beta \int w_\mu(y)\varphi_{t/a_\beta}(y-x)dy \tag{76}$$

$$\leq \Lambda_\beta \int_{\|y-z^\star\|>r_\star} w_\mu(y)\varphi_{t/a_\beta}(y-x)dy \tag{77}$$

$$\leq \Lambda_\beta \sup_{\|y-z^\star\|>r_\star} \varphi_{t/a_\beta}(y-x)\int w_\mu(y)dy \tag{78}$$

$$\mathbb{E}_{\overline{Q}}[w_\mu(y)] \leq \Lambda_\beta C_{d,\alpha\sqrt{a_\beta}}\frac{W_\mu}{r_\star^d} \leq \Delta_\alpha\Lambda_\beta. \tag{79}$$

**3. Imposing Curvature Constraints.** For any monotonicity fraction $\gamma \in (0, 1-\rho)$, a fixed positive $\beta$ satisfying

$$\rho\Lambda_\beta + \frac{\beta C_J}{\mu} \leq 1 - \gamma \tag{80}$$

$$m_\beta := \mu(1 - \rho\Lambda_\beta) - \beta C_J \geq \gamma\mu \tag{81}$$

$$\operatorname{sym} DG_{\beta,t}(x) \succeq m_\beta I \succeq \gamma\mu I \tag{82}$$

certifies $\gamma\mu$-strong monotonicity on the ball $\mathcal{R}_t$.

Hence, $m_\beta = (\mu - \rho\mu\Lambda_\beta - \beta C_J)$. Lipschitzness is immediate from combining the prior bounds:

$$\|G_{\beta,t}(x) - G_{\beta,t}(y)\| \leq L_{\text{odd}}\|x-y\| \ \forall\ x,y \in \mathcal{R}_t, \tag{83}$$

where $L_{\text{odd}} := \sqrt{M}(\mathbb{E}[\omega J] + \beta A_J)$.

Finally, set $\gamma < 1 - \rho$. Then,

$$\mu(1 - \rho\Lambda_\beta) - \beta C_J = m_\beta \geq \gamma\mu. \tag{84}$$

Rearranging gives

$$1 - \gamma \geq \frac{\beta C_J}{\mu} + \rho\Lambda_\beta. \tag{85}$$

By continuity, a small positive beta is guaranteed to exist.

$$\lim_{\beta \to 0} \left( \rho \Lambda_\beta + \frac{\beta C_J}{\mu} \right) < 1 - \gamma \tag{86}$$

□

**Corollary V.2** (Small beta becomes a Gaussian Smoothing estimator)**.** *In the limit $\beta \to 0$, the GNOME estimator becomes a standard Stein estimator with*

$$G_{0,t} := \lim_{\beta \to 0} G_{\beta,t} = \mathbb{E}_{\zeta \sim \varphi_t}[F(x + \zeta)]. \tag{87}$$

*Then, for all $0 < t < T$ and $x \in R_t := B(z^\star, \alpha\sqrt{t})$, $G_{0,t}$ is Lipschitz and at least $m_0$-strongly monotone, where*

$$m_0 = \mu - \Delta_\alpha > (1 - \rho)\mu \tag{88}$$

*Proof.* Differentiating under the expectation yields

$$DG_{0,t}(x) = D\mathbb{E}_{\zeta \sim \varphi_t}[F(x + \zeta)] \tag{89}$$

Applying Asm. 3:

$$DF(y) \succeq (\mu - w_\mu(y))I_d \tag{90}$$

$$\begin{align}
\operatorname{sym} DG_{0,t}(x) &= D\mathbb{E}_{\zeta \sim \varphi_t}[F(x + \zeta)] \tag{91} \\
&\succeq (\mu - E_{\zeta \sim \varphi_t}[w_\mu(x + \zeta)])I_d \tag{92} \\
&\succeq (\mu - \Delta_\alpha)I_d \tag{93}
\end{align}$$

Then, by the $\Delta_\alpha < \rho\mu$ requirement, the proof is complete. □

## *C. Convergence*

The above argument proves monotonicity on regions that increase with noise, however, it does not guarantee that the smoothing retains the location of the zero at the original $z^\star$. We next prove that the odd gradient's residual is bounded.

**Lemma V.3** (Vanishing odd residual)**.** *There exists some $C_\beta$ such that the drift at $z^\star$ is bounded by*

$$\|G(z^\star)\| \leq C_\beta \sqrt{t} \tag{94}$$

*Proof.* Define $u := y - z^\star$.

$$\begin{align}
P_m g_m(y) &= P_m(g_m(y) - g_m(z^\star)) \tag{95} \\
&= \int_0^1 P_m H_m(z^\star + su)uds \tag{96}
\end{align}$$

$$\begin{align}
\|P_m g_m(y)\| &\leq K\|u\| \int_0^1 (1 + s^p\|u\|^p)ds \tag{97} \\
&= K \left( \|u\| + \frac{\|u\|^{p+1}}{p+1} \right) \tag{98}
\end{align}$$

Combine Eqs. (52) and (74) with the above to get

$$C_\beta := \sqrt{M}\Lambda_\beta K \left[ \frac{\mathbb{E}\|\epsilon\|}{\sqrt{a_\beta}} + \frac{T^{\frac{p}{2}}\mathbb{E}\|\epsilon\|^{p+1}}{(p+1)a_\beta^{(p+1)/2}} \right] \tag{99}$$

$$\begin{align}
\|P_m \mathbb{E}_{Q_{m,\theta}}[g_m]\| &\leq \frac{\sqrt{t}}{\sqrt{M}} C_\beta, \ \theta \in \{-\beta, \beta\} \tag{100} \\
\|G(z^\star)\| &\leq C_\beta \sqrt{t} \tag{101}
\end{align}$$

□

**Theorem V.4** (In-Basin Convergence of Alg. 1 with population GDA)**.** *Let $G_t = G_{\beta,t}$ and suppose Lemma V.3 and Theorem V.1 hold with $m_\beta \geq \gamma\mu > 0$ and $L = L_{\text{odd}}$. Fix a $\beta \in \mathbb{R} > 0$. Choose $\eta \in (0, 2m_\beta/L_{\text{odd}}^2)$ and define $q = \sqrt{1 - 2\eta m_\beta + \eta^2 L^2}$. Then, any geometric schedule $t_{k+1} = \Gamma t_k$ satisfying*

$$\left( q + \frac{\eta C_\beta}{\alpha} \right)^2 \leq \Gamma < 1 \tag{102}$$

*guarantees that GDA iterates initialized in $\mathcal{R}_{t_1}$ remain in the monotone region and converge to $z^\star$ with*

$$\|x_k - z^\star\| \leq \alpha \sqrt{t_1} \Gamma^{(k-1)/2} \to 0 \tag{103}$$

*Proof.* Start with the monotone contraction equation [19, §2]:

$$\begin{align}
\|x_{k+1} - z^\star\| &\leq q\|x_k - z^\star\| + \eta\|G_t(z^\star)\| \tag{104} \\
&\leq (q\alpha + \eta C_\beta)\sqrt{t_k} \tag{105} \\
&\leq \alpha\sqrt{t_{k+1}} \tag{106}
\end{align}$$

Then, all iterates remain in the radius by induction. □

## *D. Discussion*

We note that the above theorem is restricted to twice-differentiable games with a monotone core about their Nash equilibrium and bounded curvature elsewhere. This includes the LQ game tested, but excludes the GAN and driving problems due to their nondifferentiability. In general, this encompasses many common differentiable control problems, given the common quadratic loss structure in the tails. Experimentally, the algorithm works for many discontinuous games; future work should explore the mathematical mechanism for this behavior.

We intend these assumptions to mirror, as near as possible, the assumptions of [25], which uses a convex core and subgaussian growth. While our proof cannot apply to every problem, we believe that it motivates the empirical behavior of the algorithm and its response to adverse game effects. Our theorem also only applies to the exact, population form of the algorithm. Extension to finite-sample solutions is left to future work.

We also note that, by Corollary V.2, we have provided, to our knowledge, the first proof and sufficient conditions for expanding monotonicity of a standard Gaussian smoothing algorithm. By the above theory, this has similar convergence properties to GNOME. However, we show empirically in the following section that standard Gaussian smoothing is typically worse than GNOME. We leave further understanding of this difference to future work.

# VI. EXPERIMENTS

In this section, we test and validate our GNOME game solver in a variety of environments of increasing complexity: First, LQ games are simple and have semianalytic solutions, allowing us to easily check exploitability and validate performance of our optimizer. Second, GANs do not have analytic solutions, but do have a breadth of research showing that conventional neural network optimizers, when rotationally stabilized, converge;

this provides us with a useful, though not analytic, baseline. Finally, the autonomous racing problem lacks clean baselines, and instead is conventionally solved with learning or sampling-based approaches [3]; in this setting, we show that our game-theoretic solver leads to lower safety violation rates compared to non-robust optimization.

We ablate 3 key properties of our optimizer: $\sigma$ annealing, $\lambda$ calculation, and the inner homotopy solver. Removing the annealing would reveal if a constant noise could be used, and this is simply a standard stochastic gradient problem. $\lambda$ calculations show whether a constant lambda is sufficient, or if in-loop calculation of temperature (as in [25], referred to as DIDA) is necessary. We also use a second method, denoted as “ESSFloor”, which bisects the necessary $\lambda$ to maintain a minimum Effective Sample Size (ESS). The inner solver ablation reveals how much stabilization the inner solve requires based on the improved monotonicity. Generally, strong monotonicity allows GDA to converge, while 0-monotonicity requires OGDA or EGDA.

The problems and their optimization parameters are listed below, increasing in approximate difficulty. Throughout the following sections, we use “ConstHi” to denote the constant higher sigma, “ConstLo” for the lower sigma, and “Standard” for the annealed sigma on a geometric schedule to show that the annealing schedule is vital to the diffusion process. “LinearStandard” indicates a linearly interpolated schedule instead of geometric.

| | $\sigma^{(1)}$ | $\sigma^{(N)}$ | $N$ | $n_{\text{s}}$ | $d$ | $H$ | Evals |
|---|---|---|---|---|---|---|---|
| LQ | 0.6 | 1e-3 | 500 | 100 | 40 | 20 | 100 |
| GAN | 0.1 | 1e-2 | 20000 | 2000 | 2467 | N/A | 10 |
| Racing | 0.6 | 1e-2 | 1000 | 100 | 600 | 150 | 100 |

## *A. LQ*

*1) Environment:* LQ games feature semi-analytic solutions via standard Riccati iteration. Thus, they are very useful as early stage validation. In particular, we use a two-player finite-horizon discrete-time zero sum game. The game has state $z$ and dynamics of the form

$$z_{t+1} = az_t + bu_t + cw_t \tag{107}$$

where $a$ represents dynamics, $b$ the input matrix, $u$ the inputs, $c$ the adversarial input gain, and $w$ the adversary inputs. The objective is

$$\ell_1 = -\ell_2 = \sum_{t=1}^{H} (qz_t^2 + ru_t^2 - sw_t^2) \tag{108}$$

where $H$ is time horizon and $q,\ r,\ s > 0.0$ are weighting values for state and input. Thus, player 1 seeks to stabilize the system and player 2 seeks to destabilize, and both are penalized for having large inputs.

*2) Baseline:* The baseline LQ game is solvable with a Riccati equation. This allows us to calculate an exact Nash equilibrium.

*3) Metrics:* Since this problem allows for exact computation of solutions, the exploitability of each solution can be directly calculated. Exploitability is the difference of each agents’ best response and its optimized value. Smaller values are better.

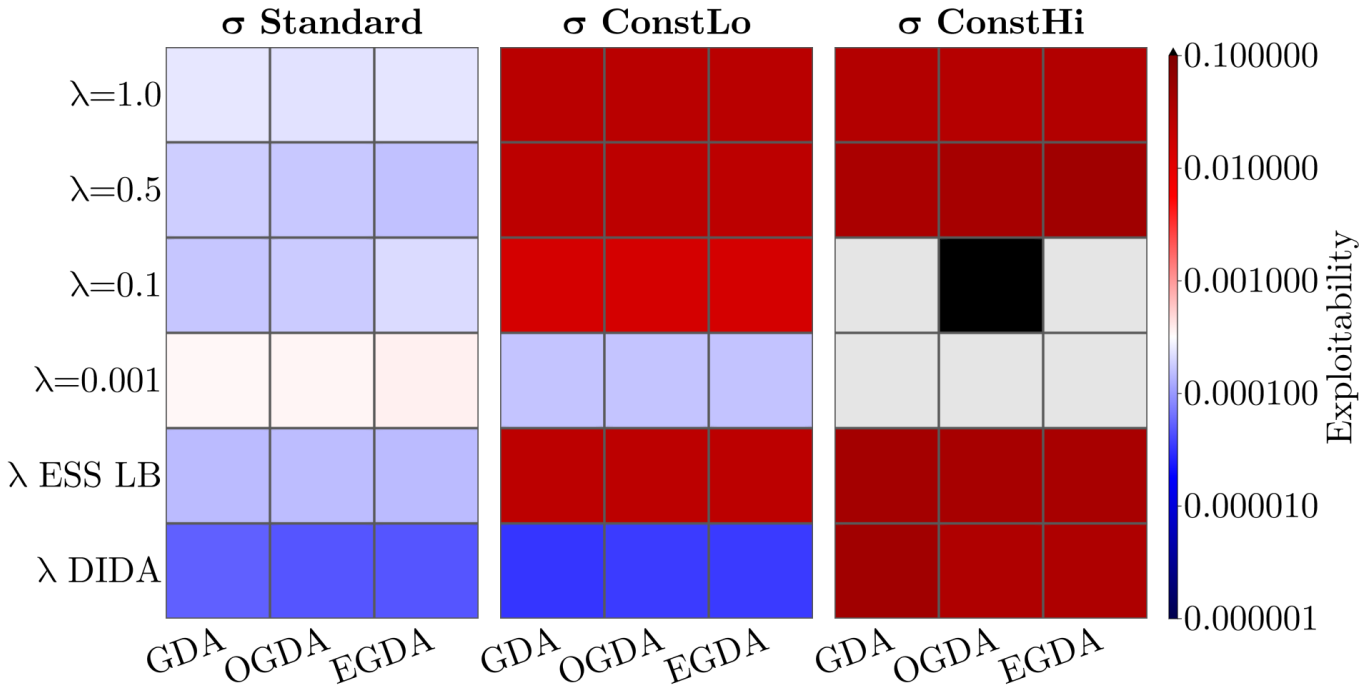

Fig. 3: Various ablations applied to the LQ game experiment using GNOME, n=100. Lower exploitability is better. Generally, the standard geometric annealing schedule performs best, the inner solver has little effect, and the selection of $\lambda$ algorithm is only significant for the non-annealed noise schedule

*4) Results:* Ablating the LQ problem reveals that simple GDA is sufficient, DIDA performs the best across the board, and annealing is necessary when $\lambda$ is not properly selected. Annealing DIDA, moderate $\lambda$, and the ESSFloor all approach zero exploitability, with the remaining error attributable to noise, indicating our algorithm successfully solves the LQ benchmark problem. Annealing configurations reach exploitability of $< 10^{-4}$, clearly indicating convergence for this problem.

## *B. GAN*

*1) Environment:* GANs are a challenging class of neural networks where two networks are trained in opposition to each other: A generator seeks to generate data that closely matches a training set, while a discriminator seeks to separate the generated and real data. This forms a game that is globally nonmonotone, and, historically, was difficult to stabilize due to rotations [12]. While the rotation problem has been solved, the nonmonotonicity problem has not been fully solved.

We seek to solve the 8Gaussian problem from the GAN literature [15], in which the training data is comprised of 8 Gaussian distributions arranged in an octagon. This game makes it easy to diagnose failures like mode collapse, in which the generator successfully replicates most modes but misses some. We use ReLu networks with a total of 2467 parameters. The generator is appended with a $\tanh$ layer to keep best responses bounded. A representative GAN is shown in Fig. 4.

The loss function for this problem is given as

$$\ell_1 = -\ell_2 = \mathbb{E}[\log s(D(x_{\text{real}}))] + E[\log(1 - s(D(G(z))))], \tag{109}$$

wherein $G$ and $D$ are the generator and discriminator models, $z \sim \mathcal{N}(0, I_4)$ are the latent samples, and $x_{\text{real}}$ are samples from the dataset. Agent 1 is the generator and 2 the discriminator. $s$ is the sigmoid function.

This loss encourages the generator to generate samples that the discriminator cannot differentiate from the dataset, while the discriminator seeks to maximize its own accuracy.

*2) Baseline:* In addition to GNOME, we use an Adam optimizer as a benchmark. We use Adam learning rates of

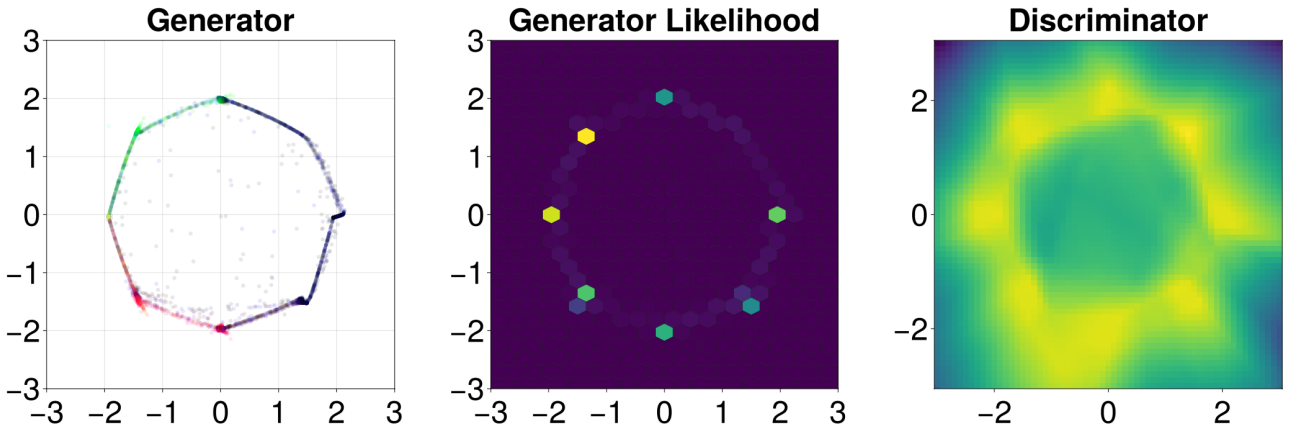

Fig. 4: 8Gaussian gan. The left figure shows generator particles, the middle, a generator heatmap, and the right panel a discriminator likelihood heatmap. Note the missing upper-right data: this is the described mode-collapse failure caused by falling into a local solution. GNOME prevents this by seeking solutions that are less globally exploitable.

$3 * 10^{-4}$ and $1.2 * 10^{-3}$ for the generator and discriminator, respectively, with 50000 steps. Differing step sizes are used in order to stabilize the game [13]. Both methods are implemented in Julia's [5] Flux [14] library, accelerated with CUDA, and both run for an approximate wall clock time of 3 minutes.

We note that ADAM has no guarantees implying global convergence, only local. We illustrate this failure mode with the 2d game shown in Fig. 5, intended to illustrate the infinite saddle points present in the GAN problem.

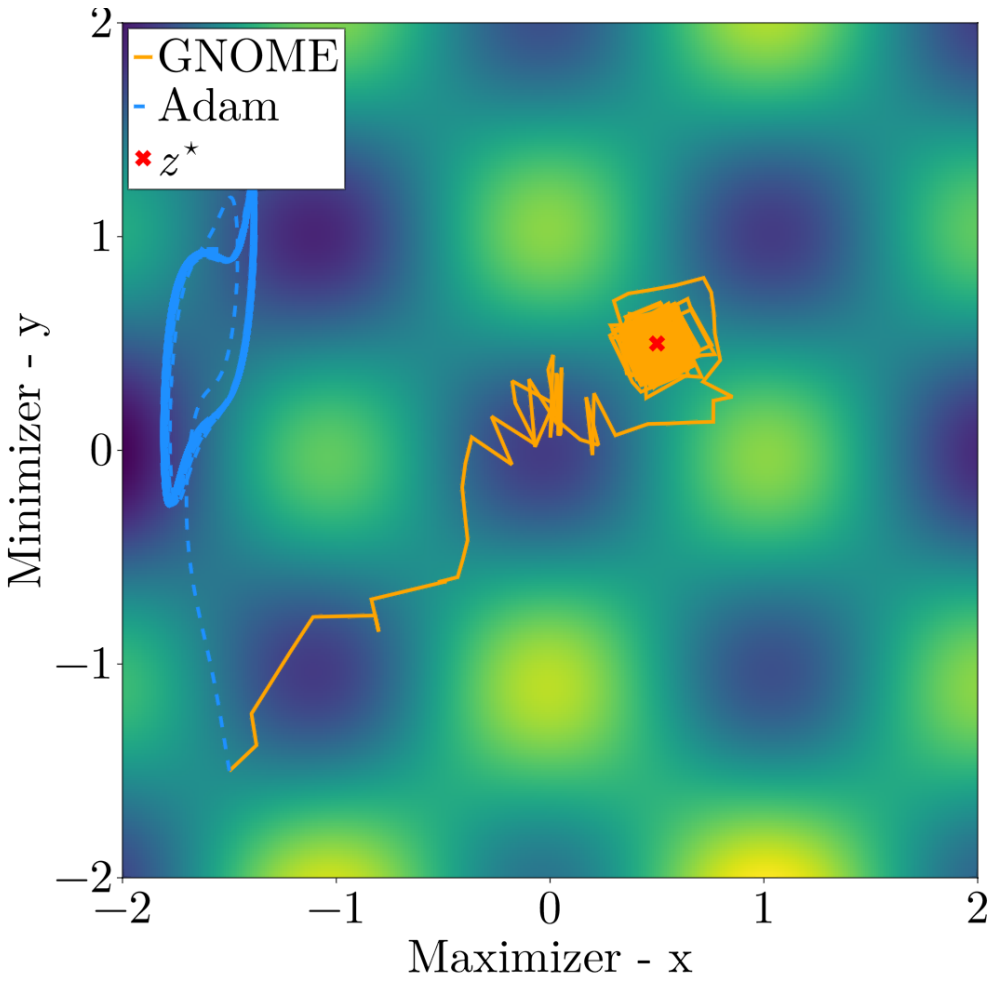

Fig. 5: An illustrative failure mode of Adam on the game $\ell_1 = -\ell_2 = \sin(3(x-0.5))\sin(3(x-0.5)) + 0.1((x-0.5)^2 - (x-0.5)^2)$. The quadratic part adds a weak global regularization, while the product of $\sin()$s provides the many-saddle behavior desired to show local failures. In this example, converges to a limit cycle about a spurious local saddle instead of the global solution, while GNOME approaches the global solution.

*3) Metrics:* We also use Adam as our best response oracle, configured with a total of 5 unique restarts and 5000 steps per restart with a learning rate of $10^{-3}$. Since the best response is a scalar optimization instead of a game, we use a single learning rate. Similarly, fewer steps are required due to the lack of rotation in the scalar problem. This allows calculation of the approximate exploitability, using the Adam-optimized best response.

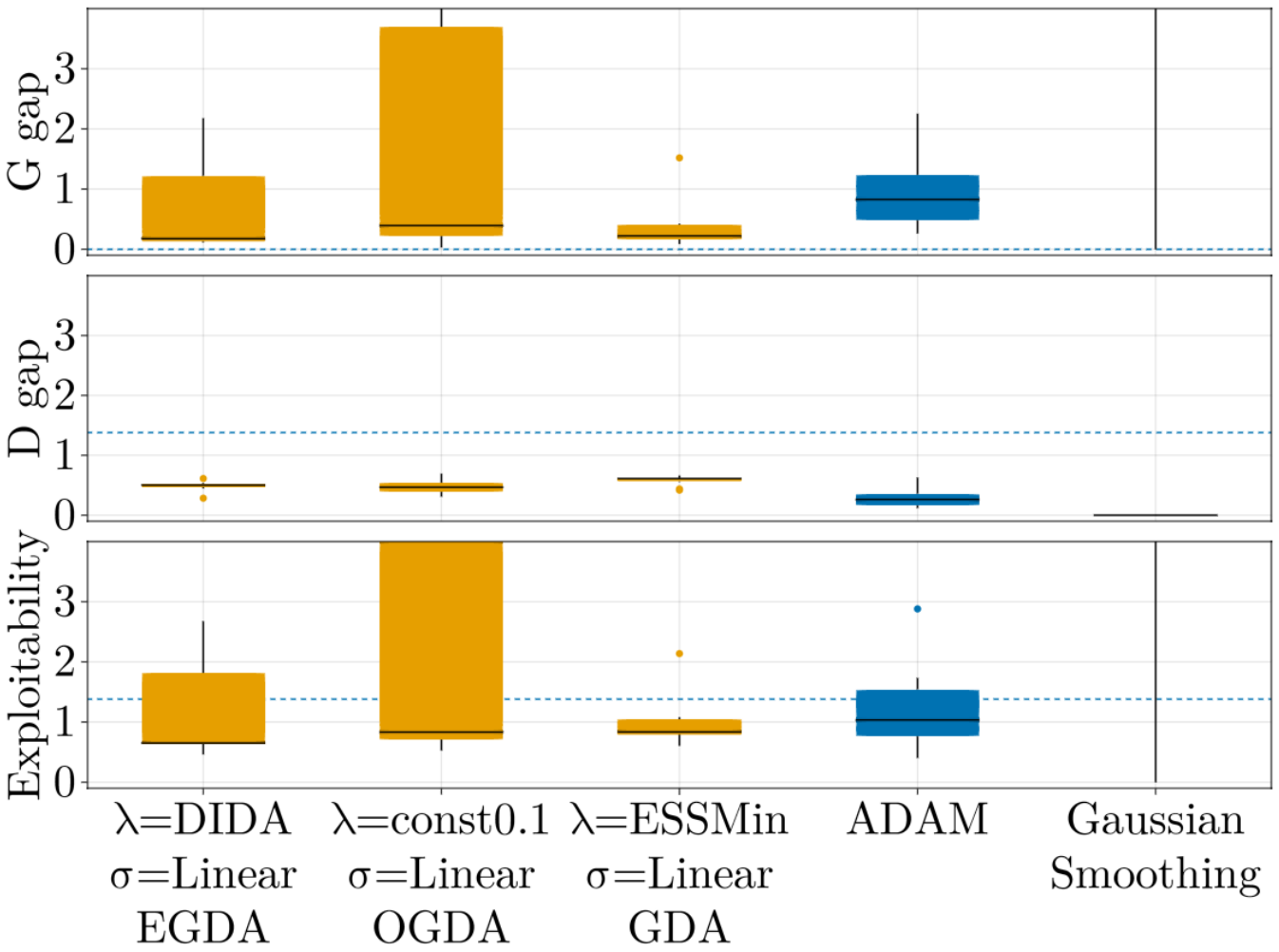

Fig. 6: Selected ablations for the GAN problem ($n = 10$): we choose GNOME with best median, best lowest upper quartile, and best constant $\lambda$, followed by two baselines. Dashed lines show the performance of a network with zeroed weights (ie, untrained). Our best performing configurations outperform Adam despite being zeroth-order on a differentiable problem. Gaussian smoothing diverges in all but one outlier. Lower exploitability is better.

*4) Results:* Applying GNOME to the GAN problem shows that the algorithm outperforms two-timescale Adam in the median run, reaching $0.65$ median estimated exploitability vs Adam's median of $1.0$. In addition to the two shown above, a number of other configurations also outperform Adam but are omitted for brevity. In all cases, an annealed $\sigma$ is required to converge. The inner VI solver has little impact, with GDA performing just as well as the stabilized methods. This is consistent with the proposed mechanism.

Varying $\lambda$ configurations have mild impact, with ESSFloor having the lowest interquartile range, DIDA having the lowest median but large spread, and a fixed $\lambda$ performing moderately well but only when properly tuned. This aligns with the results from the LQ experiment, which also showed sensitivity to $\lambda$: proper tuning performs just as well as the automatic methods, but can require significant empirical tuning time.

Of note in this experiment, linear interpolation of $\sigma$ performs significantly better than the standard geometric decay. The geometric sequence is not mathematically required but is generally accepted for this class of algorithms. The linear schedule causes a slower contraction of the monotone radius; we hypothesize that, for this class of problems, this slower contraction is required for the iterates to remain in the monotone basin.

## *C. Autonomous Racing*

*1) Environment:* Robust control problems consider a dynamical system in which the noise is posed as an adversarial agent. In this case, we consider a car-driving problem where cars seek to get around a track as quickly as possible avoiding collisions. This problem is strongly nonlinear and nonconvex.

This difficulty extends to the game setting. Further information on this environment and its reward is available in [3].

We modify the environment in three ways: first, the reward term that seeks to stay on the centerline of the track is removed. This reward shaping was overly conservative and led to zero violations and less aggressive trajectories. Secondly, we reuse the same nonlinear and discontinuous dynamics model, adding a noisy term to the lateral force and moment. Finally, we add a linearized LQR controller to the car which follows the noise-free path when subjected to a disturbance. This keeps the perturbed trajectory bounded, allowing us to pose this as a robust-control problem instead of unbounded open-loop uncertainty.

We denote the car agent's inputs as $u$ and the adversarial forcing as $w$. The random forcing and moment are then

$$F_x \sim \mathcal{N}(0, [4000 \min(1, |w_{t,1}|)]^2) \tag{110}$$

$$M_z \sim \mathcal{N}(0, [4000 \min(1, |w_{t,2}|)]^2). \tag{111}$$

The objective of the vehicle agent is:

$$\ell_1 = \sum_t^H -2\|\text{vel}(\mathbf{z}_t)\| + 5 * 10^3 \mathbb{1}_{\beta_{\text{slip}}}(\mathbf{z}_t) + 10^6 \mathbb{1}_t(\mathbf{z}_t), \tag{112}$$

where $\mathbf{z}_t$ is state, vel is the velocity of the state, and $\mathbb{1}$s are indicator variables for sideslip $\beta_{\text{slip}}$ and track violation, respectively. The state is unrolled over time through the dynamics model. The adversarial agent is simply $\ell_1$ negated, with an additional quadratic cost on the standard deviation of the noise.

$$\ell_2 = -\ell_1 + \sum_t^H 10^{-6} \|4000 w_t\|^2 \tag{113}$$

Put plainly, the car wants to maximize speed while staying on the track, the noise desires to push the agent off the track or into large sideslip while minimizing its control input. An example result is shown in Fig. 7: For $H = 150$ (15 seconds), the car gets partway around the first curve with both algorithms. However, the scalar optimizer's perturbed samples violate the track boundary, GNOME keeps most samples inside the track.

*2) Baseline:* This problem does not have a suitable baseline. To this end, we use a standard implementation of MBD and compare safety violation rates.

*3) Metrics:* Since this problem doesn't have a standard baseline, we use a safety violation rate. We calculate the fraction of Monte Carlo rollouts that violate the track boundary, and report this as the violation fraction.

*4) Results:* GNOME provides safer trajectories than standard MBD, as expected. Ablations reveal that the annealing schedule is required; with fixed $\sigma$ yielding very poor rewards, consistent with other experiments. Both a constant $\lambda$ and ESSFloor provide strong rewards and low constraint violation rates. In this environment, DIDA converges to a low-reward strategy. This is due to the high cost associated with track violations – large variation in reward blows up the variance and thus drastically increases $\lambda$, resulting in an excessively smoothed target distribution. The ablations show that inner solve (GDA, OGDA, EGDA) do not strongly affect this experiment, suggesting that the noise term mollifies anti-monotonicity.

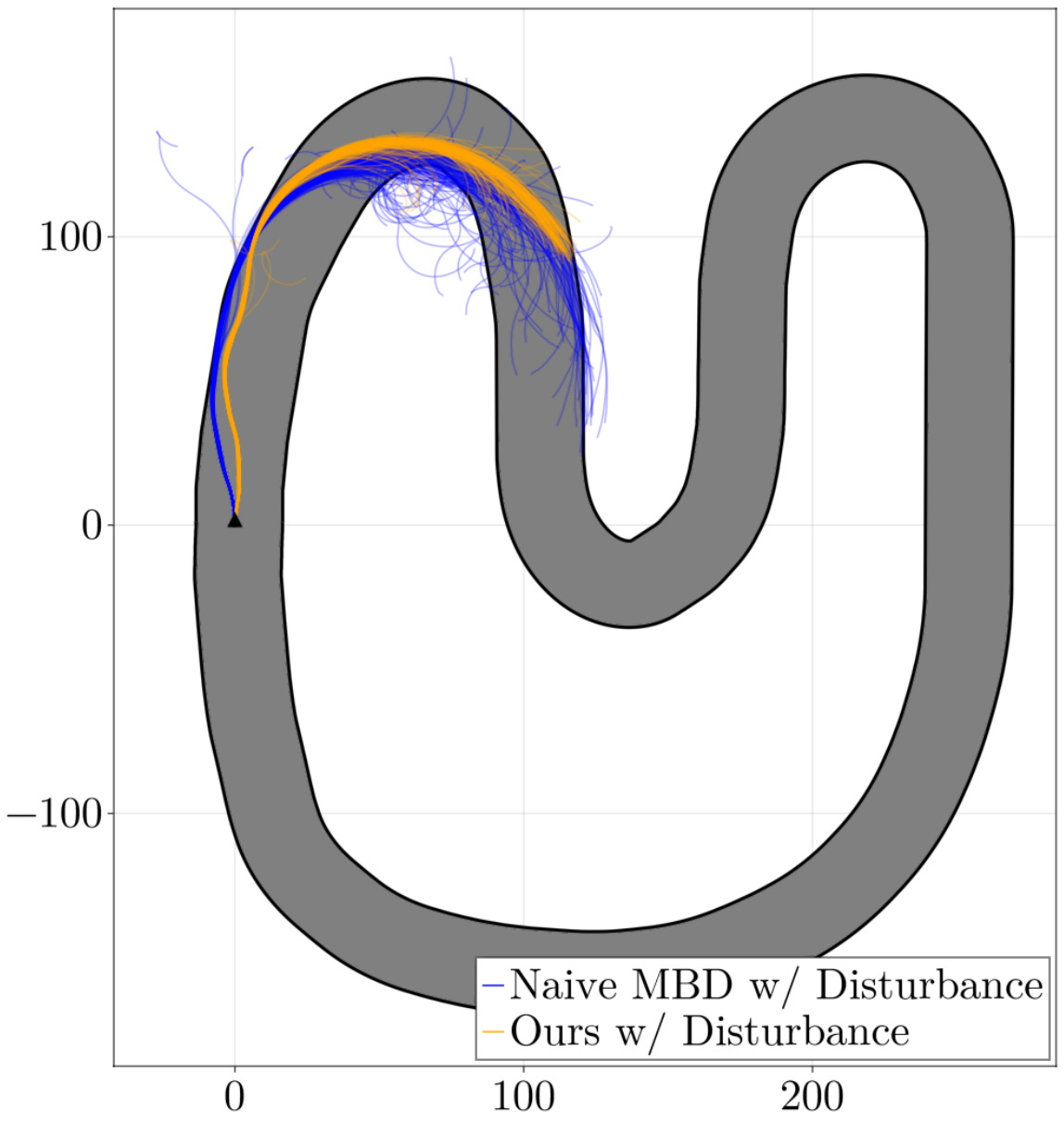

Fig. 7: Car racing track and associated trajectories for maximum noise. Figure shows Monte Carlo noise applied to a single MPC solve. Standard MBD achieves higher distance but violates the track constraints when subject to noise, while the robust solver has few violations. The starting pose is shown by the black triangle.

The ablation in Figure 8 shows the results of this study. As expected, standard MBD finds a higher reward in the zero-noise case; however, as noise increases, it is quickly dominated by all annealed variations of GNOME. We selected the shown ablations based on highest zero-noise reward and lowest high-noise violation rate.

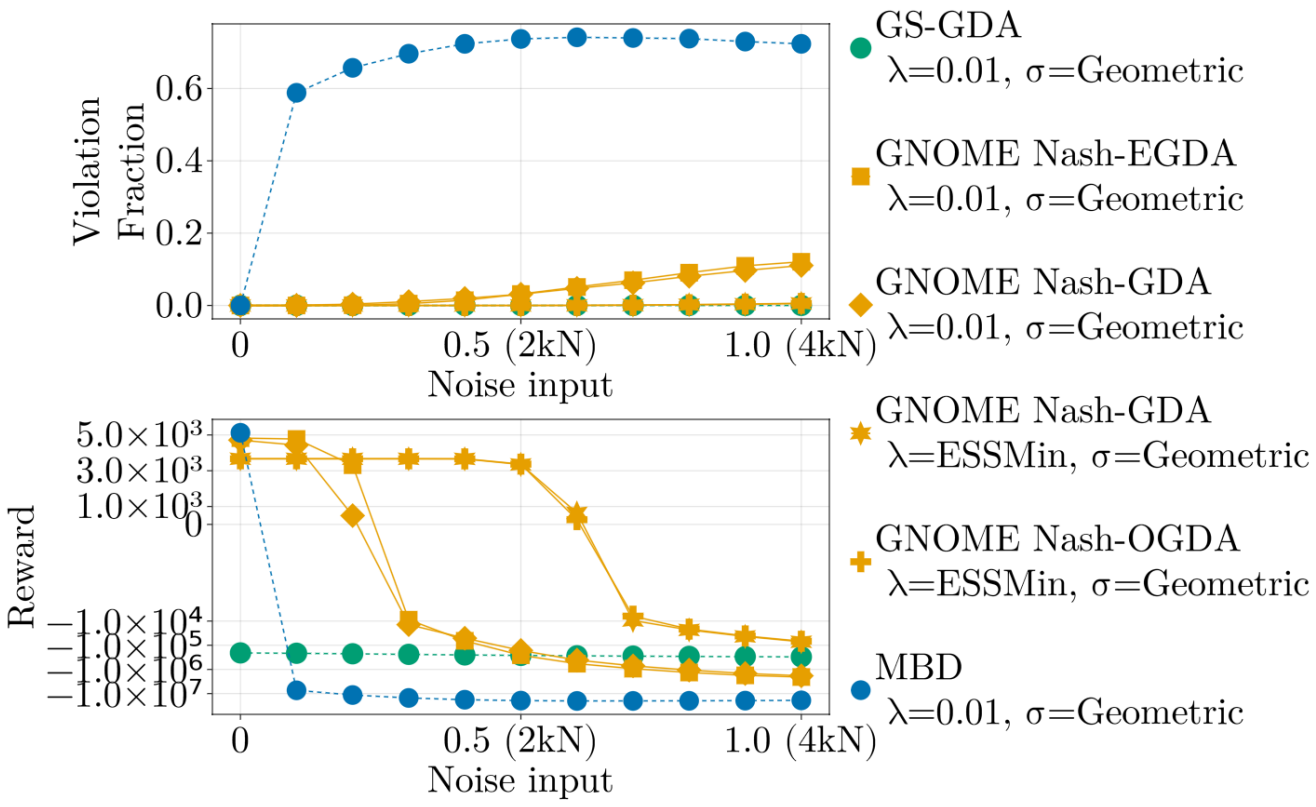

Fig. 8: Chart showing constraint violations on the car racing experiment. Linear scale on $(-5000, 5000)$, $\log_{10}$ elsewhere to capture large reward variability. Note that the Gaussian smoothing baseline does not converge, and instead drives a very conservative path with low reward.

The relevant charts show the mean reward and mean violation rate. Violation rate is defined as the portion of sampled trajectories (1000 per optimizer solves, total $10^5$ Monte Carlo rollouts per configuration) that exit the track. The robust control scheme successfully drops the violation rate from $75\%$ to $12\%$ in the comparable reward case, or $0.5\%$ with the more conservative equilibria.

## VII. Conclusion

Overall, results confirm GNOME as a promising novel game solver: LQ games converge to near-zero exploitability in the noise floor, an approximate GAN exploitability of 0.65 vs Adam's of 1.0. We show a reduction in safety violations from $75\%$ to $< 12\%$ on a nonlinear robust control problem without an analytic baseline. GNOME's theory confirms the progressive monotone expansion of challenging nonmonotone games, forming a new, game-theoretic dual of SBO's progressive convexification.

## Funding

This work was supported by Sandia National Laboratories and the United States Air Force Research Laboratory (AFRL). Sandia National Laboratories is a multimission laboratory managed and operated by National Technology & Engineering Solutions of Sandia, LLC, a wholly owned subsidiary of Honeywell International Inc., for the U.S. Department of Energy's National Nuclear Security Administration. under contract DE-NA0003525, SAND2026-29747R. This paper describes objective technical results and analysis. Any subjective views or opinions that might be expressed in the paper do not necessarily represent the views of the U.S. Department of Energy or the United States Government. This work is sponsored by the Air Force Research Laboratory, Munitions Directorate (RWTA), Eglin AFB, FL under contract A2308-057-089-003242. Opinions, findings and conclusions, or recommendations are those of the authors and do not necessarily reflect the views of the sponsoring agencies.